\documentclass[conference]{IEEEtran}
\usepackage{times}
\usepackage[numbers,sort&compress]{natbib}
\usepackage{multicol}
\usepackage[bookmarks=true]{hyperref}
\usepackage{graphicx}
\usepackage{capt-of}

\usepackage{amsmath}
\usepackage{booktabs}
\usepackage{xcolor}
\newcommand{\doi}[1]{doi: \href{https://doi.org/#1}{\nolinkurl{#1}}}  
\newcommand{\DtoL}{Design-to-Learning}
\newcommand{\BtL}{Build-then-Learning}
\newcommand{\FigD}{B}                       
\newcommand{\FigB}{A}                       
\newcommand{\p}{\mathbf{p}}
\hypersetup{
   pdftitle={asFinger: Harnessing Parametric Design for Robot Learning with A Simple Finger},
   pdfauthor={Jinqi Wei, Zhibin Li, Mohamad Halwani, Dunxing Zhang, Jia Pan, Fang Wan, Chaoyang Song},
   pdfsubject={Robotics},
   pdfkeywords={design-to-learning; parametric design; robot learning; tactile sensing}
}
\begin{document}
\title{asFinger: Harnessing Parametric Design for Robot Learning with A Simple Finger}
\author{\authorblockN{
    Jinqi Wei\authorrefmark{1},                         
    Zhibin Li\authorrefmark{1},                         
    Mohamad Halwani\authorrefmark{1},                   
    Dunxing Zhang\authorrefmark{1},                     
    Jia Pan\authorrefmark{2},                           
    Fang Wan\authorrefmark{3}\authorrefmark{4}, and     
    Chaoyang Song\authorrefmark{1}\authorrefmark{4}}    
    \authorblockA{\authorrefmark{1}Mohamed bin Zayed University of Artificial Intelligence, Abu Dhabi, United Arab Emirates}
    \authorblockA{\authorrefmark{2}The University of Hong Kong, Hong Kong SAR, China}
    \authorblockA{\authorrefmark{3}Southern University of Science and Technology, Shenzhen, China}
    \authorblockA{\authorrefmark{4}Corresponding Emails: wanf@ieee.org (F.W.) and songcy@ieee.org (C.S.)}
    }
\twocolumn[{%
\renewcommand\twocolumn[1][]{#1}%
\maketitle
\vspace{-6pt}
\begin{center}
    \includegraphics[width=\textwidth]{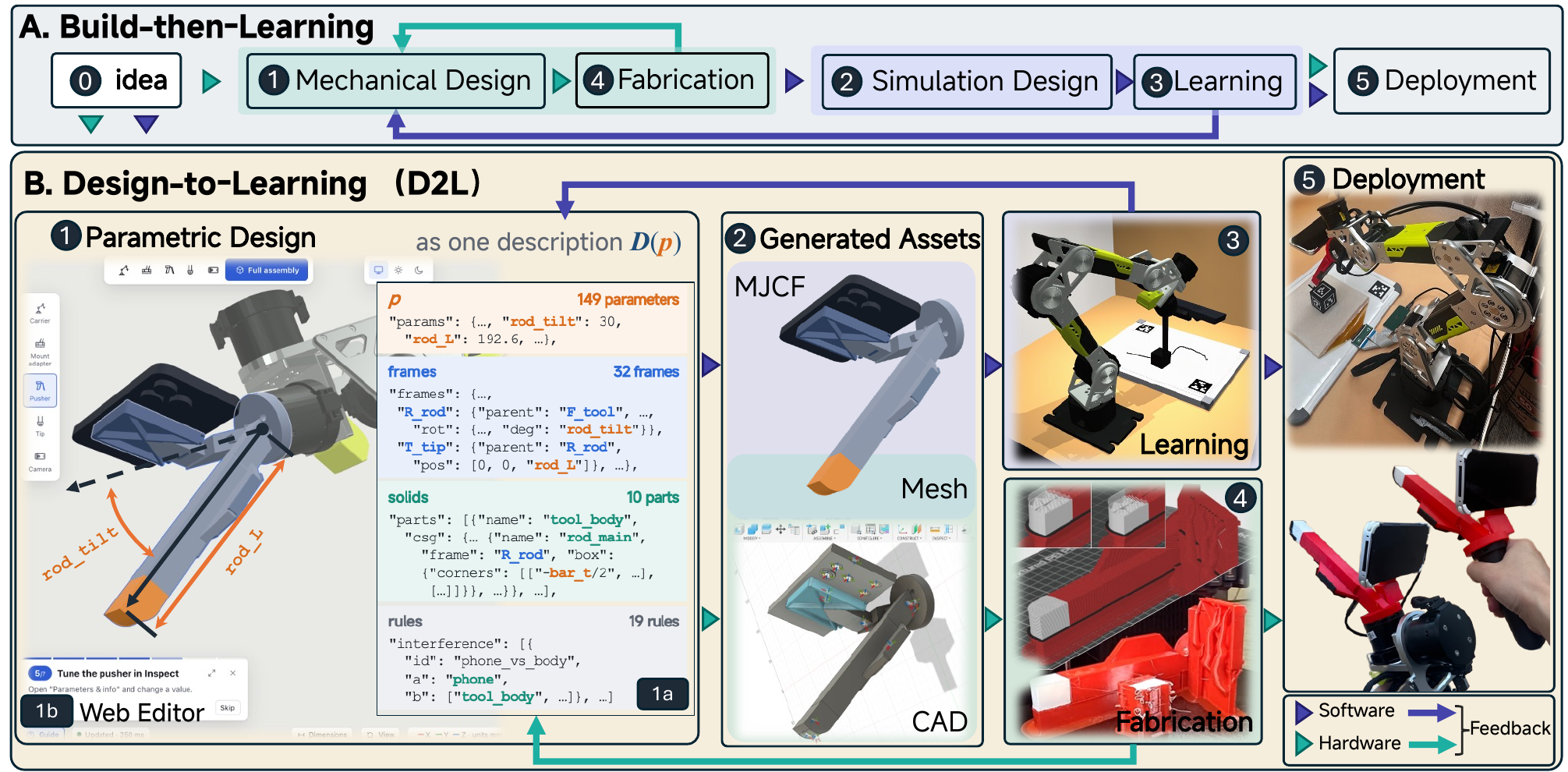}
    \captionof{figure}{\DtoL{} (D2L) compared with \BtL{}. \textbf{(\FigB)}~\BtL{}. Development follows the idea~(0): mechanical design, fabrication, simulation design, and learning follow one another. \textbf{(\FigD)}~\DtoL{}. The finger is designed once as a parametric design description $D(\p)$ (1a: parameters, frames, solids and rules), adjusted in a web editor (1b) or in natural language through an LLM harness plug-in. The description generates three consistent assets (2): a mesh, an MJCF model and an editable CAD model with its edit history. Learning (3) and fabrication (4) run at the same time, and both send feedback to the description, so algorithm and hardware are improved together; the same finger is deployed on the arm and in the hand (5). Blue arrows carry software feedback; green arrows carry hardware feedback.}
    \label{fig:loop}
\end{center}
\vspace{4pt}
}]
\begin{abstract}

    Robots are usually developed in a line, which we call \emph{\BtL{}}: a mechanism is designed, fabricated, and a simulation model is built by hand; only then are policies learned. We propose \emph{\DtoL{}} (D2L). The system is designed once, as a parametric \emph{description}. From this description we generate, within seconds, three consistent assets: a mesh that is both printed and simulated, an MJCF model for learning, and an editable CAD model with its full edit history for manufacturing. Learning and fabrication then run in parallel, and both send their results back to the description. The description, its generators, its rules, and these feedback loops form a \emph{harness} for the design: with an idea in hand, we design the system, specify the intent, build feedback loops, and test the idea within hours.

    We study D2L on the simplest end-effector, a finger with zero degrees of freedom that carries a phone as its camera and a high-density tactile skin on its tip; we call it asFinger. The same finger mounts on different robots and on a hand-held grip, so a person and a robot use the same tool. Trained policies in simulation chose the finger's camera before anything was printed, and one operator recorded 590 real demonstrations of flipping a cube in 78 minutes. Policies trained on these demonstrations use the tactile skin during contact, when the finger hides the contact from its own camera: on the real arm, touch raises the share of successful flips from 54\% to 64\% and halves the attempts in which the finger misses the cube.

\end{abstract}
\IEEEpeerreviewmaketitle
\section{Introduction}
\label{sec:Intro}

    Robot hardware and robot learning are developed by different people, one after the other: mechanical designers design a mechanism and have it fabricated, and learning researchers then build a simulation model by hand, calibrate it, collect data, and train policies. We call this order \emph{\BtL{}} (Fig.~\ref{fig:loop}\FigB). Each group waits for the group before it, and neither can easily change the other's part: the designer does not know what the policy needs to see or feel, and the learning researcher cannot move a camera by a centimeter without a new part, a new model and a new calibration. We propose \emph{\DtoL{}} (D2L, Fig.~\ref{fig:loop}\FigD). The system is designed once as a parametric \emph{description}; the fabrication files and the learning model are both generated from it, so they agree by construction, and learning and fabrication run at the same time. With an idea in hand, people \emph{design the system}, \emph{specify the intent} and \emph{build feedback loops}. We call the description with its generators, rules and loops a \emph{harness} for the design: inside it, an idea is checked in geometry within a second, tested by learning in simulation within hours, and printed within hours.

    We study D2L on the simplest end-effector we know: a rigid finger with no joint. Many everyday actions need only one finger: pushing an object, pressing a button, swiping a screen, flipping a box~\citep{mason1986mechanics, lynch1996stable}.
    Such a finger prints in a few hours, mounts on any simple arm and is also held in the hand, so the whole loop, from a description to a learned policy on a real robot, can be closed and measured. We call this finger, with its description and its tools, \emph{asFinger}, with three insights.

        \emph{One parametric design description, with a harness, moves hardware and learning together.}
        Policies choose the design in simulation, before it is printed. We present the description, its generators and a web editor.
    
        \emph{A simple finger is a learning platform.} With a phone as its camera and a tactile skin on its tip, a finger with no joint learns a contact task on a simple arm. The same finger mounts on other robots and, in the hand, records data anywhere, alone or in pairs. We describe the finger and its setup, and we record a real dataset of 590 demonstrations.
    
        \emph{Touch shows what the camera cannot see.} During a flip, the finger covers the contact in its own camera image. The tactile skin records this contact, and policies use it. We analyze the real touch data and report policy results with and without touch, offline and on the real arm.

\section{Related Work}
\label{sec:Related}

    \textbf{From CAD to simulation, and design in simulation.} Exporters turn a finished CAD model into a robot description for simulation~\citep{onshape2robot, acdc4robot}, and researchers have measured the gap between these models and the real robot~\citep{collins2019realitygap}. In D2L the order is reversed: the CAD model, the simulation model and the fabrication files are all generated from one description. Agent tools now let a language model write CAD programs from text and export meshes and robot models~\citep{texttocad}; there each part is a new program, while in D2L the language model only fills in a short description, and one generator and one set of rules give the part, its CAD model and its simulation model. Other work optimizes gripper fingers~\citep{ha2020fit2form}, tool shapes~\citep{li2023toolmorph} and hand designs~\citep{xu2021diffhand} in simulation, and UMI~\citep{chi2024umi} designs a gripper together with its data pipeline; we compare designs by the policies trained on them, and we check that a design can be built before training.

    \textbf{Hand-held data collection.} Hand-held devices that copy the robot's end-effector let people record demonstrations without a robot~\citep{song2020grasping, shafiullah2023dobbe, chi2024umi, wu2025magiclaw}, and can also include tactile sensing~\citep{zhu2025touchwild, liu2025vitamin}. Our hand-held and robot fingers come from one description, so they share the phone pose, fingertip, and tool frame.

    \textbf{Touch and policies.} Touch combined with vision improves grasping and contact-rich manipulation~\citep{calandra2018more, lee2019making, huang2024vitac}, with optical sensors~\citep{yuan2017gelsight} or pressure arrays~\citep{sundaram2019stag}. Our fingertip carries an iontronic tactile skin~\citep{li2026iontronic}, and we use Diffusion Policy~\citep{chi2023diffusion}.

\section{Problem Statement \& Research Questions}
\label{sec:ProbState}

\subsection{Problem Statement}

    Let $\p \in \mathcal{P}$ collect the design parameters; for the finger, $\p = (L_\mathrm{rod}, T_\mathrm{rod}, d_\mathrm{cam}, \dots)$. A \emph{description} is a function
    \begin{equation}
        D:\ \p \ \mapsto\ \big(\mathcal{F}(\p),\ \mathcal{G}(\p),\ \mathcal{R}(\p)\big)
        \label{eq:desc}
    \end{equation}
    that returns named frames $\mathcal{F}$, solids $\mathcal{G}$ placed on these frames, and the outcome of the rules $\mathcal{R}$ that a buildable design must satisfy. Three generators $B_k$ turn the same $D(\p)$ into three assets:
    \begin{equation}
        a_k = B_k\big(D(\p)\big), \qquad k \in \{\mathrm{mesh},\ \mathrm{mjcf},\ \mathrm{cad}\}.
        \label{eq:assets}
    \end{equation}
    The mesh is printed and also serves as the visual body in simulation; the MJCF model is used for learning, and the CAD model is further edited and manufactured.

    In \BtL{}, the steps of one iteration follow one another, and the simulation model is made by hand after the part exists:
    \begin{equation}
        T_\mathrm{BtL} = t_\mathrm{design} + t_\mathrm{fab} + t_\mathrm{model} + t_\mathrm{learn}.
        \label{eq:tbtl}
    \end{equation}
    In D2L the assets are generated in $t_\mathrm{gen}$, with a second for the mesh and the MJCF model and a few seconds for the CAD model, and learning and fabrication run at the same time:
    \begin{equation}
        T_\mathrm{D2L} = t_\mathrm{design} + t_\mathrm{gen} + \max\big(t_\mathrm{fab},\ t_\mathrm{learn}\big),
        \label{eq:td2l}
    \end{equation}
    so one iteration takes the design time plus the longer of the two.

    A candidate $c = (\p, \pi)$ is a design with a policy $\pi$ trained for it, with task success $J_\mathrm{sim}(c)$ in simulation and $J_\mathrm{real}(c)$ on the real robot.
    Many candidates that pass the rules can be compared in simulation before one is fabricated:
    \begin{equation}
        c^\star = \operatorname*{arg\,max}_{c \in \mathcal{C},\ \mathcal{R}(\p)\ \mathrm{pass}} J_\mathrm{sim}(c),
        \qquad
        h^\star = \mathrm{Fab}\big(a_\mathrm{mesh}(\p^\star)\big).
        \label{eq:select}
    \end{equation}
    This selection is useful if it transfers to the real part: for most pairs of candidates,
    \begin{equation}
        J_\mathrm{sim}(c_i) > J_\mathrm{sim}(c_j)\ \Rightarrow\ J_\mathrm{real}(c_i) \ge J_\mathrm{real}(c_j),
        \label{eq:rank}
    \end{equation}
    and the fabricated part $h^\star$ agrees with $D(\p^\star)$ on the quantities a policy depends on: the fingertip and camera frames, mass, and inertia.

\subsection{Research Questions}

    \begin{itemize}
        \item[\textbf{RQ1}] \emph{One description for learning and fabrication.} Can one editable description drive policy learning and fabrication at the same time, with no robot model rebuilt by hand? What does one iteration cost, and do choices made in simulation hold on the fabricated finger (Eq.~\ref{eq:rank})?
        \item[\textbf{RQ2}] \emph{What a simple finger can learn.} How much can a finger with no joint learn from demonstrations on a simple arm? Can teleoperated robot data and freely collected hand data, using the same finger, train one policy?
        \item[\textbf{RQ3}] \emph{What touch adds.} When does a tactile fingertip help a policy? Does touch help during contact, when the finger hides the contact from its own camera?
    \end{itemize}

\section{Methods}
\label{sec:Methods}

\subsection{Design-to-Learning with a Harness}

    D2L has five steps (Fig.~\ref{fig:loop}\FigD): parametric design, generation of the three assets, learning in simulation, mesh fabrication, and deployment on the arm and in the hand. The finger is written as one parametric design description $D(\p)$, in a web editor or in natural language through an LLM harness plug-in. Learning and fabrication run at the same time; both report back to the description, never to each other's files, and each report is an edit of a few parameters. The rules state the designer's intent and are checked at every generation, so any change that breaks the design is reported immediately and not trained or printed. A person, a parameter search or a language model can propose a change; in every case the same rules are checked, and the same assets come out.

\subsection{Design Description and Web Editor}

    \textbf{A description made for three assets.} We designed the description (Fig.~\ref{fig:loop}, 1a) so that one text can give three consistent assets. It has four parts: parameters $\p$, frames $\mathcal{F}$, solids $\mathcal{G}$ and rules $\mathcal{R}$. The frames form a simple tree of named coordinate systems that starts at the carrier flange: mount face, rod, tool center point (TCP), phone, and its cameras. A frame is fixed relative to its parent or \emph{solved}: the solver places the phone so that the fingertip appears at a chosen height in the image, at a chosen distance $d_\mathrm{cam}$ from the lens. The solids are built from a small, carefully chosen set of basic shapes: boxes, cylinders and spheres, combined by union and subtraction. These shapes are the collision shapes of MuJoCo~\citep{todorov2012mujoco}; they are exact bodies in a CAD program and easy to convert to a mesh. The rules check that the design can be built and that the camera gives the expected view.

    \textbf{The web editor} (Fig.~\ref{fig:loop}, 1b) runs the description and its generators in a browser. The user \emph{chooses} carrier, mount, pusher, tip and phone from lists and \emph{edits} a parameter, and sees the new assembly, with its dimensions drawn on the model, in under a second. The editor \emph{checks} the rules after every change and draws an overlap between two parts in red on the model. It \emph{exports} the three assets; an add-in rebuilds the CAD model from the same description inside the CAD program. An interactive guide leads a new user through these functions step by step, and a design can be passed on as a link.

    \textbf{Three consistent assets} (Fig.~\ref{fig:loop}, 2).
    (i)~The \emph{mesh} is printed directly and is the visual body in simulation.
    (ii)~The \emph{MJCF model} is the asset for learning: the added shapes as collision shapes, the mass and the inertia computed from the full solids, and the named frames of the TCP and the cameras.
    (iii)~The \emph{CAD model} is the asset for further engineering: a CAD project in which every solid and every operation appears in the edit history, so a designer can keep editing it and send it to manufacturing. Because the three assets come from the same frames and solids, they share geometry, frames and mass. One system design therefore moves both sides forward: the learning researcher gets a model to train on, and the hardware designer gets a part to print and a CAD model to work on.

\begin{figure}[t]
        \centering
        \includegraphics[width=\columnwidth]{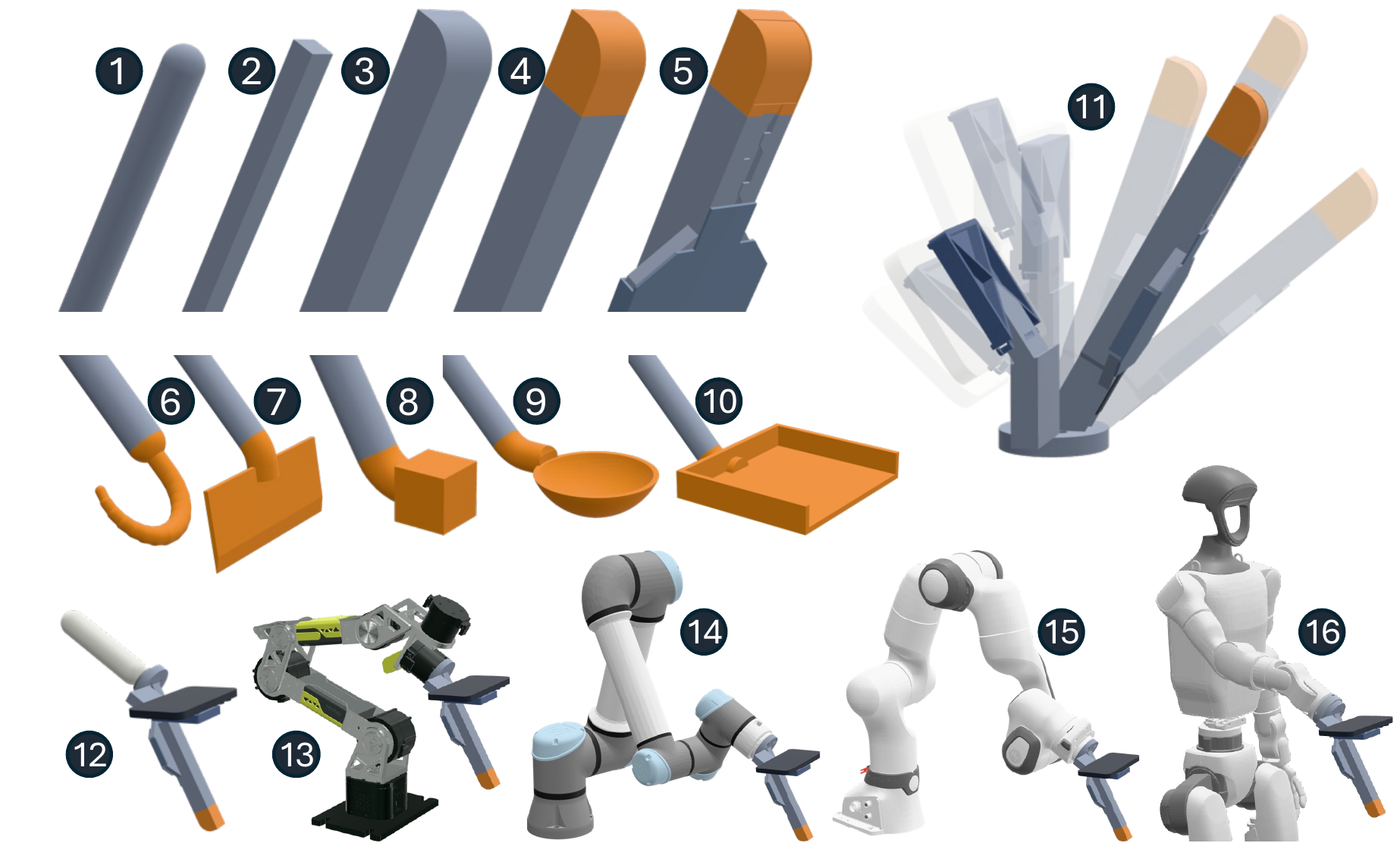}
        \caption{The family of fingers that one description gives. \textbf{(1--5)}~Pushers and tips: the ball end of the round rod~(1), the flat end of the square bar~(2), and the pad with a rigid tip~(3), with a soft tip~(4) and with a soft tip and the tactile skin~(5). \textbf{(6--10)}~Heads of other tools, built from natural-language requests: a hook~(6), a wiper~(7), a pounding block ~(8), a scoop~(9), and a tray~(10). \textbf{(11)}~The rod length and the rod tilt of the pad finger are parameters: transparent, a longer rod and two other tilts, with the phone placed each time again. \textbf{(12--16)}~The tactile finger on five carriers, at one scale: the hand-held grip~(12), the desktop arm~(13), a UR5e~(14), a Franka FR3~(15) and a humanoid~(16).}
        \label{fig:family}
    \end{figure}

    \textbf{From language to a description.} A description is short, structured text, so it can also be generated from a natural-language request. We built an LLM harness for this, as a command line and as a plug-in for coding agents: a language model fills in a short brief, and the same generator and rules build and check the result. We built heads 6 to~10 of Fig.~\ref{fig:family} this way.

\subsection{A Simple Finger}

    \textbf{Three parts.} The finger (Fig.~\ref{fig:setup}C) has three parts: a \emph{pusher}, which is the rod that touches the objects; an \emph{iPhone Pro} that runs the asMagic app and serves as a camera and pose sensor; and a \emph{mounting flange}. The flange bolts to the last link of an arm or to a hand-held grip, so the robot finger and the hand finger are the same tool (Fig.~\ref{fig:setup}A).

    \textbf{Pusher and camera.} The pusher of the tactile finger (5 in Fig.~\ref{fig:family}) is a $22{\times}22$\,mm bar of length $L_\mathrm{rod} = 192.6$\,mm, tilted by $T_\mathrm{rod} = 30^\circ$ from the flange axis. It ends in a rounded tip, a quarter cylinder of radius 15\,mm. The phone sits in a magnetic holder in landscape, with its lens $d_\mathrm{cam} = 163.3$\,mm from the TCP, so the fingertip and the object in front of it are in the image. For the rear lenses, we use the ultra-wide one (vertical field of view $88^\circ$, compared with $57^\circ$ for the wide lens), a choice made by policies in simulation (Sec.~\ref{sec:r1}).

    \textbf{Tactile skin.} An iontronic tactile skin~\citep{li2026iontronic} is wrapped around the soft TPU tip (Fig.~\ref{fig:setup}D,\,E): a thin, flexible sheet with a high-density array of sensing units, spaced as closely as 300\,$\mu$m apart. Our tip has $48{\times}48$ sensing units, covers $20{\times}20$\,mm and gives a pressure image at 56\,Hz. A thin, elastic outer skin covers the skin, with small soft pillars; it increases friction between the tip and the object and protects the sensing film.

    \textbf{Several fingers for several robots.} The finger is a family of parts (Fig.~\ref{fig:family}). The description covers six carriers, three pushers, two tips and six phone models. We have printed five fingers, the pushers and tips~1 to~5 of Fig.~\ref{fig:family}. In this paper, we use two of them as examples: the round rod, with a diameter of 15\,mm, for the camera study (Sec.~\ref{sec:r1}), and the tactile finger for cube flipping. The grip frame is identical to the robot flange, so the hand and robot share the phone pose, fingertip, and tool frame for every variant.

\subsection{Setup and Data Collection}

    \begin{figure}[t]
        \centering
        \includegraphics[width=0.8\columnwidth]{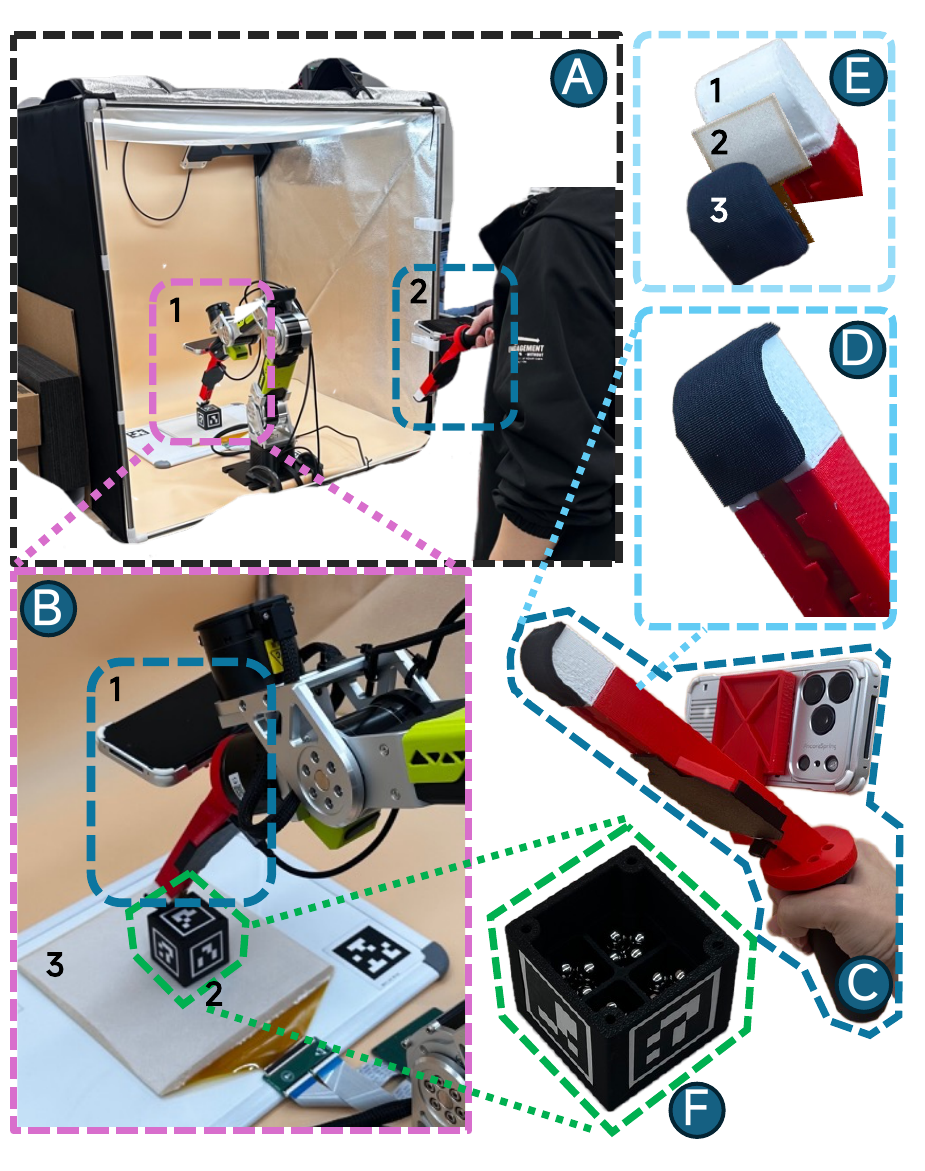}
        \caption{Setup of the finger and arm. (A)~Teleoperation: the arm~(1) works inside a cage, an 80\,cm box closed on five sides, with its own lights, so the lighting is controlled. The operator~(2) moves an identical hand-held finger; the arm follows. (B)~On the arm: the finger with its phone~(1), the fiducial cube~(2) and the tactile mat~(3). (C)~The hand-held finger: the pusher, an iPhone Pro with the asMagic app and the same mounting flange, here on a grip. (D)~The tip: the rigid body (red, PETG) and the soft tip (white, TPU) are printed as one piece and joined by interlocking teeth. (E)~Layers of the tip: soft tip~(1), iontronic tactile skin~(2) and high-friction outer skin~(3). (F)~The fiducial cube, with a marker on each of its six faces.}
        \label{fig:setup}
    \end{figure}

    \textbf{Arm, cage and fiducial cube.} A simple six-axis desktop arm carries the finger inside a \emph{cage} (Fig.~\ref{fig:setup}A). The main task is to flip a \emph{fiducial cube} (Fig.~\ref{fig:setup}B,\,F). The cube has a side of 50\,mm, is printed hollow, and carries a fiducial marker on each of its six faces, so a camera can tell which face is up and where the cube is. Trays with steel balls inside change the cube's weight and center of mass without changing its appearance: we use an empty cube (37\,g) and one with 32 steel balls on one side (123\,g). A second phone above the cage records the scene to check the result. A tactile mat under the cube (Fig.~\ref{fig:setup}B), with $48{\times}48$ sensing units on $19{\times}19$\,cm, records the pressure between the cube and the table in 441 of the 590 demonstrations.

    \textbf{Two ways to collect data with the same finger.} The hand-held finger and the robot finger are isomorphic: the same pusher, the same phone pose and the same flange. \emph{Teleoperated robot data}: the operator holds the hand-held finger in front of the cage, its phone streams its pose, and the robot finger follows (Fig.~\ref{fig:setup}A). This provides high-quality data in a controlled environment, with the robot state recorded. \emph{Hand-held data}: a person uses the finger directly, with no robot, in any environment and on any object (Fig.~\ref{fig:gallery}); with one finger in each hand, the two tips hold an object between them, lift it and carry it. Each hand-held episode stores what the phone records: the camera image, depth image, camera pose, and inertial measurements. These recordings share the same phone pose, fingertip, and tool frame as the teleoperated robot data, so we can add both data types to the same training set.

\subsection{Simulation from the Description}

    The training environment is generated together with the part. The MJCF model of the finger, with its collision shapes, mass and inertia, and the frames of its TCP and cameras, is generated from the description at the same time as the printed mesh (Eq.~\ref{eq:assets}). It is attached to the carrier model and placed in the task scene, and training can start. The finger is never modeled again for simulation. For design comparisons, the tables have random appearances, and scripted experts use the true state, so many fingers can be compared quickly. The same model is also placed in a scene of the real setup that runs the same control code as the real arm, so a policy can be run there before it goes to the arm.

\subsection{Policies}

    \textbf{Inputs.} A policy receives the image of the wrist camera (V), the tool pose (P), the instructed direction and, if touch is used, the pressure image (T). From the two latest observations, it predicts the next 15 tool-pose targets at 10\,Hz.

    \textbf{Learned policies.} Diffusion Policy (DP)~\citep{chi2023diffusion} uses a ResNet-18 image encoder, a small CNN for the pressure image and a 1D U-Net. To see what touch adds, we train DP on 419 episodes (13,700 samples at 10\,Hz) for 20,000 steps, once with the inputs V+P and once with V+P+T, three seeds each.

\section{Experiments}
\label{sec:Results}

\subsection{Experiment Setup}

    \textbf{Tasks.} \emph{Push-T} in simulation compares finger designs. \emph{Cube flipping}, on the real arm with the tactile finger, asks the finger to flip the fiducial cube in an instructed direction: away from the robot, toward the robot, to the left or to the right.

    \textbf{Real data.} We collected all real robot data by teleoperation with the hand-held finger. Cube flipping: 590 episodes, 300 with the 37\,g cube and 290 with the 123\,g cube, and 142 to 149 for each of the four directions; each episode records the wrist camera at 60\,fps, the pressure image of the fingertip at 56\,Hz and the arm state at 150\,Hz. One flip takes 3.2\,s (median). After cleaning, 577 episodes remain: 493 are successful flips used for policy learning, 419 for training, and 74 held out for testing.

    \textbf{Measures.} In simulation we report task success. On held-out real episodes we report the \emph{offline error}: the distance between the tool position that a policy predicts and the one that the operator commanded. We average over the 15 predicted steps (now to $+1.4$\,s), over the whole episode, and \emph{in contact} (the 0.6\,s after the fingertip first touches the cube). \emph{Hold still} is the error of predicting no motion.

\subsection{Result 1 (RQ1): Iterating a Design is Fast}
\label{sec:r1}

    \textbf{The camera is chosen by policies, before printing.} We generated nine round-rod fingers ($L_\mathrm{rod}$ 150--210\,mm, $T_\mathrm{rod}$ 20--40$^\circ$, $d_\mathrm{cam}$ 135--180\,mm, phone angle 45--65$^\circ$) and trained DP on Push-T for each finger and for the wide and the ultra-wide lens, with about 490 demonstrations per finger and 100 test runs per case. In simulation, tables appear randomly, and scripted experts using the true state provide the demonstrations. Over the nine fingers the ultra-wide lens reaches 94.9\,/\,97.3\,/\,93.0\% on the default table, on tables like the training tables and on new tables, against 91.8\,/\,92.9\,/\,86.7\% for the wide lens, and it wins for 8, 9 and 8 of the nine fingers. The geometry inside this range matters less (86--97\% on new tables). This simulation sweep fixed the ultra-wide lens in the description before printing. Four of the nine fingers fail the rule that phone and body must not overlap, by 3--9\,cm$^3$. They were trained like the others and reach 91--95\% in simulation, so task success alone does not show that a design cannot be built; the harness rule check stops such designs before training and printing.

    \textbf{One iteration takes less than a day.} Table~\ref{tab:time} lists the time for each step of one iteration, including tactile finger and cube flipping. A design change takes about ten minutes, and its assets are generated and checked within seconds. Printing takes 2 to 9\,h, but it needs no person, and learning in simulation can run beside it. One DP model trained in about one hour on a single GPU. From a change of the design to policies trained on real data, one iteration fits in a day; the slow steps of \BtL{}, drawing the part again and building its simulation model by hand, are not needed (Eqs.~\ref{eq:tbtl},~\ref{eq:td2l}).

    \begin{table}[t]
        \centering
        \caption{Time of the steps of one iteration (data and training: cube flipping with the tactile finger).}
        \label{tab:time}
        \setlength{\tabcolsep}{5pt}
        \begin{tabular}{@{}lr@{}}
        \toprule
        step & time \\
        \midrule
        change of the design (description, editor) & about 10\,min \\
        mesh, MJCF model and rule check & 0.6--0.7\,s \\
        CAD project with its edit history & a few seconds \\
        printing, by material and structure & 2--9\,h \\
        590 real demonstrations, one operator & 78\,min \\
        building the training set & 6\,min \\
        training one DP model & 61--62\,min \\
        \bottomrule
        \end{tabular}
        \\[2pt]
        {\scriptsize Generation on a 4-core CPU. Data: recording session time without pauses longer than two minutes. Training: 20,000 steps on a single GPU.}
    \end{table}

\subsection{Result 2 (RQ2): Learning to Flip a Cube}
\label{sec:r2}

    \begin{figure}[t]
        \centering
        \includegraphics[width=\columnwidth]{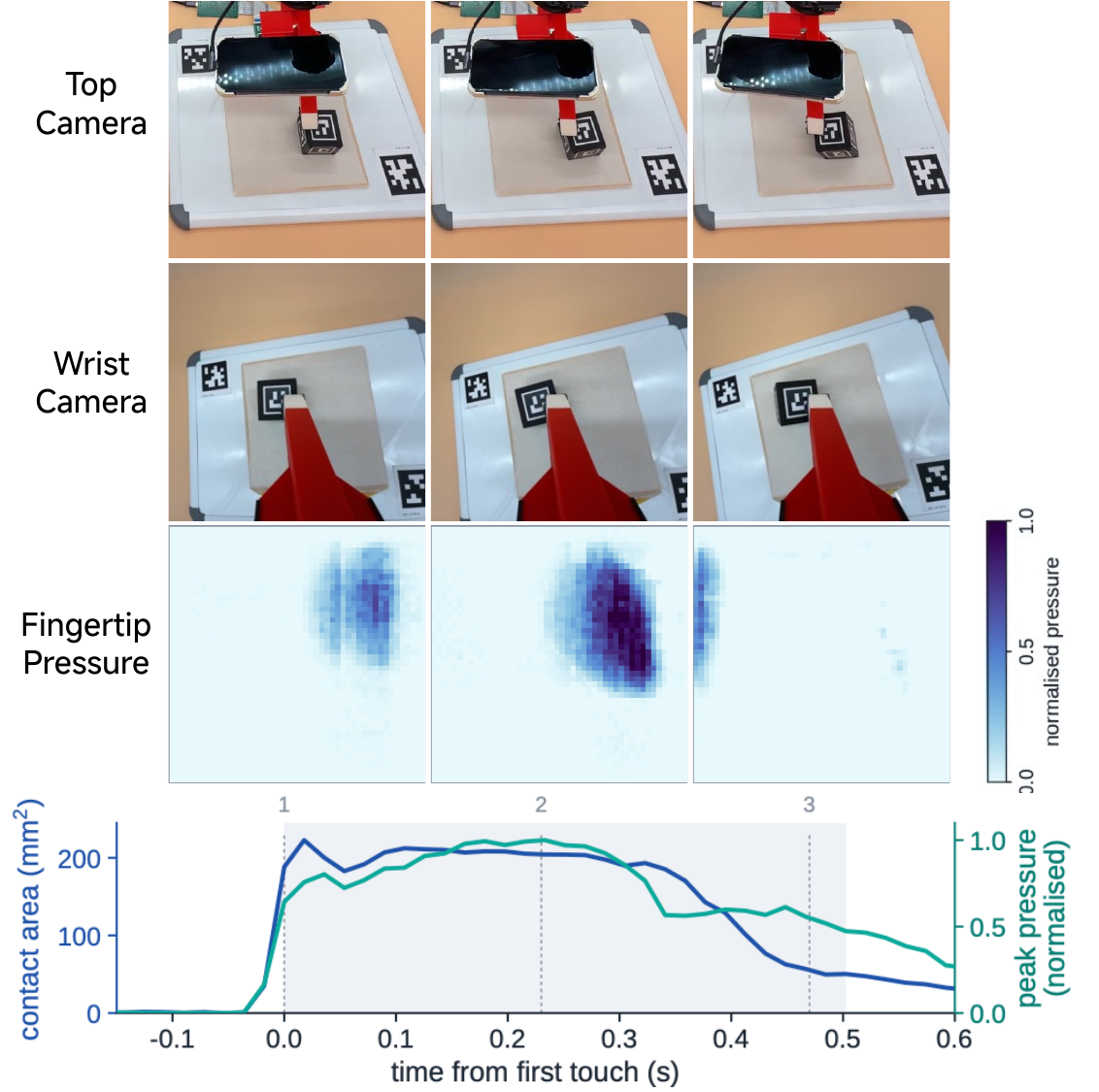}
        \caption{A teleoperated flip of the 123\,g cube to the right on the real arm, at the first touch (1, 0\,s), the pressure peak (2, $+0.23$\,s) and shortly before the release (3, $+0.47$\,s). Rows: top camera, wrist camera, and fingertip pressure image ($48{\times}48$ sensing units, as seen from the wrist camera; normalized pressure). The finger covers the contact in the wrist image; the pressure image shows it. Bottom: contact area in mm$^2$ (left axis) and normalized peak pressure (right axis) against the time from the first touch; shaded: the contact; dashed lines: the moments 1 to 3.}
        \label{fig:flipdata}
    \end{figure}

    \textbf{Data collection.} One operator recorded the 590 flips in 78\,min, about one flip every 8\,s including placing the cube again. The four directions and the two cubes are covered evenly, with 70 to 78 episodes for each combination. There is nothing to grasp or open or close, so each episode is one short motion.

    \textbf{Policies learn the flip.} We measure the offline error of DP on the 74 held-out episodes. With V+P, the error is 19.7\,mm, versus 57.9\,mm for holding still; with V+P+T, it is 19.0\,mm (Table~\ref{tab:flip}). The same policy handles both cubes: with V+P+T (first seed) the error is 19.2\,mm on the 37\,g cube and 19.0\,mm on the 123\,g cube.

    \begin{table}[t]
        \centering
        \caption{Real cube flipping with the tactile finger: offline DP error and flips on the real arm.}
        \label{tab:flip}
        \setlength{\tabcolsep}{3pt}
        \begin{tabular}{@{}lccccc@{}}
        \toprule
        & \multicolumn{2}{c}{offline error (mm)} & \multicolumn{3}{c}{real arm, flips\,/\,attempts} \\
        \cmidrule(lr){2-3} \cmidrule(l){4-6}
        inputs & overall & in contact & 37\,g cube & 123\,g cube & both cubes \\
        \midrule
        V+P   & $19.7{\pm}0.1$ & $23.1{\pm}0.4$ & 39/66 (59\%) & 35/72 (49\%) & 74/138 (54\%) \\
        V+P+T & $19.0{\pm}0.2$ & $21.9{\pm}0.2$ & 51/69 (74\%) & 39/71 (55\%) & 90/140 (64\%) \\
        \bottomrule
        \end{tabular}
        \\[2pt]
        {\scriptsize V: wrist image. P: tool pose. T: pressure image of the fingertip. Offline: 74 held-out episodes, error averaged over the 15 predicted steps (now to $+1.4$\,s), mean $\pm$ standard deviation over three training seeds. Real arm: flips in the instructed direction\,/\,attempts.}
    \end{table}

    \textbf{On the real arm.} We ran the first-seed models of both policies on the real arm, on both cubes and in the four directions: 278 attempts. V+P+T flips the cube in the instructed direction in 90 of 140 attempts (64\%) and V+P in 74 of 138 (54\%) (Table~\ref{tab:flip}).
    No attempt flipped the cube in a wrong direction.

    \textbf{Line pushing with the round rod.} The round-rod finger was also used for a second task on the same arm, pushing a cube along a hand-drawn line to its end. Trained on 219 teleoperated demonstrations and run 20 times each, the vision-language-action model $\pi_{0.5}$~\citep{pi05} pushes the cube past the end of the line 8 times, DP 4 times and the world action model Fast-WAM~\citep{fastwam2026} never; $\pi_{0.5}$ and Fast-WAM are fine-tuned with LoRA.

\subsection{Result 3 (RQ3): What Touch Adds}
\label{sec:r3}

    \textbf{Touch records the contact that the camera cannot see.} At the moment of the flip, the fingertip is on the cube, and the finger itself covers the contact in the image of the wrist camera. The tactile skin records it (Fig.~\ref{fig:flipdata}). Over the 577 episodes after cleaning, pressure rises to its peak 0.15--0.30\,s after the first touch; contact lasts 0.3--0.6\,s, and about 1100 of the 2304 sensing units are pressed at the peak.

    \textbf{Policies use touch during contact.} In contact, touch lowers the error from $23.1 \pm 0.4$ to $21.9 \pm 0.2$\,mm over three seeds; every seed with touch is below every seed without. With the pressure image set to zero at test time, the contact error rises to 27.6\,mm and the predicted path changes by 14.1\,mm.

    \begin{figure}[t]
        \centering
        \includegraphics[width=\columnwidth]{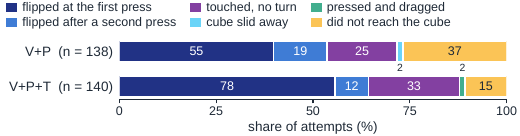}
        \caption{What happened in each of the 278 attempts on the real arm, both cubes together: the policy with the wrist image and the tool pose (V+P, 138 attempts) and with touch added (V+P+T, 140 attempts). Numbers are attempts.}
        \label{fig:outcomes}
    \end{figure}

    \textbf{With touch, the policy reaches the cube.} We sorted the 278 attempts by what happened (Fig.~\ref{fig:outcomes}). Without touch, the finger never touches the cube in 37 of 138 attempts (27\%). With touch, this happens in 15 of 140 attempts (11\%), and the cube flips on the first press in 78 attempts, compared with 55 without touch. The pressure image tells the policy whether the fingertip is on the cube. In most other failures, the fingertip touches the cube, but it does not turn (25 without touch, 33 with touch); 40 of these 58 attempts are with the heavy cube.

    \textbf{The center of mass decides the flip of the heavy cube.} The steel balls of the 123\,g cube lie on one side. For 104 attempts with this cube, the camera above the cage records the cube's pose at the start. When the heavy half is at the bottom, the cube flips in 3 of 15 attempts; when it is on the side opposite the flip direction, in 8 of 22. In all other poses it flips in 40 of 67 attempts (60\%). Both policies show this pattern.

\section{Discussion \& Limitations}
\label{sec:Discuss}

    \begin{figure}[t]
        \centering
        \includegraphics[width=\columnwidth]{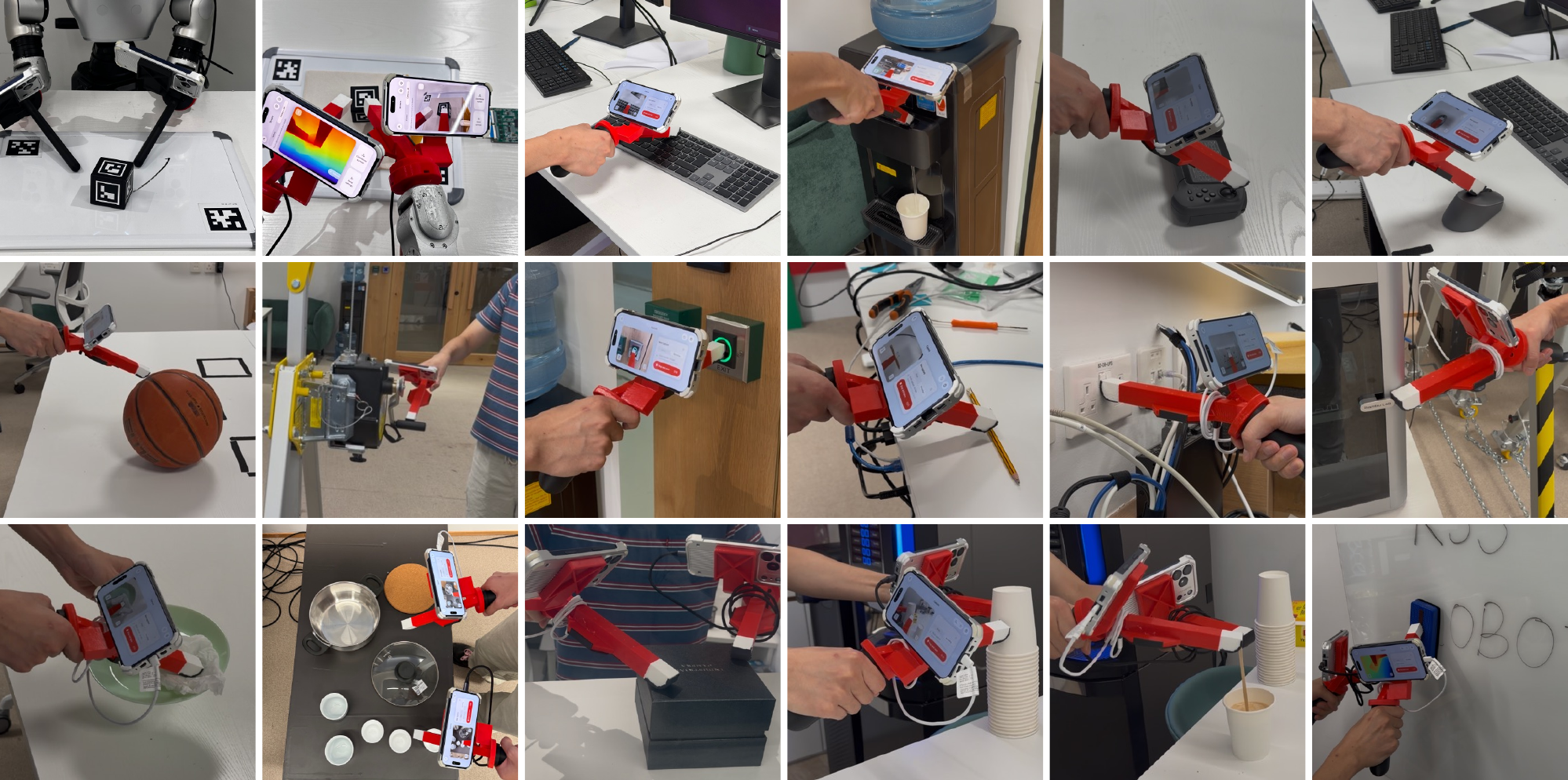}
        \caption{Data collection with the same finger in real scenes.}
        \label{fig:gallery}
    \end{figure}

    \textbf{Potential fingers.} The same description can give other tools with no joint, by editing $\p$ and the frame tree or from a request in natural language: a hook that pulls, a wiper that presses and holds down, a block for pounding, a scoop and a tray (heads 6 to~10 of Fig.~\ref{fig:family}). The recordings in Fig.~\ref{fig:gallery} already show the present finger in everyday scenes, alone and in pairs.

    \textbf{Limitations.} The finger has no joint, so one finger cannot grasp; it pushes, presses and flips, and two fingers hold an object between them.

    \textbf{Future work.} For RQ1, two or three variants chosen in simulation will be printed; we will check that every print agrees with its description and that the real order of variants and policies matches the simulated one. For RQ2, we will compare policies trained on teleoperated data, on hand-held data, and on both on the real arm. For RQ3, we will repeat the heavy cube flips with the heavy half in each position equally often, with V+P and with V+P+T, to see whether touch lets the policy adapt to the center of mass.

\section{Conclusion}
\label{sec:Conclusion}

    We proposed \DtoL{}: a system designed once as a parametric description, from which its mesh, MJCF model, and CAD model are generated, so learning and fabrication run in parallel. For a finger with no joint, one description was enough to choose the camera in simulation, print the finger, and train policies on real data within a day. The finger learns to flip a cube in an instructed direction from 419 teleoperated demonstrations. Touch lowers the offline error during contact, and on the real arm its clearest effect comes earlier: the finger misses the cube less often.

\bibliographystyle{plainnat}
\bibliography{References}
\end{document}